\documentclass[conference]{IEEEtran}
\usepackage{times}
\usepackage[numbers]{natbib}
\usepackage{amsmath,amssymb}
\usepackage{graphicx,booktabs,array}
\usepackage[table]{xcolor}
\definecolor{oursblue}{RGB}{230,241,253}
\definecolor{policyblue}{RGB}{37,99,170}
\usepackage{multirow,tabularx}
\usepackage{tikz}
\usepackage{pgfplots}
\pgfplotsset{compat=1.18}
\usetikzlibrary{arrows.meta,positioning}
\usepackage{pifont}
\usepackage[T1,OT1]{fontenc}%
\usetikzlibrary{arrows.meta,positioning,calc,shadows.blur,patterns,fit,backgrounds}
\usepgfplotslibrary{groupplots}

\definecolor{zInk}{HTML}{223145}
\definecolor{zMuted}{HTML}{637185}
\definecolor{zLine}{HTML}{DCE3EB}
\definecolor{zSoft}{HTML}{F5F8FC}
\definecolor{zNight}{HTML}{0E1829}
\definecolor{zNightLine}{HTML}{22314D}
\definecolor{zGrasp}{HTML}{328DF8}\definecolor{zGraspD}{HTML}{125FB3}\definecolor{zGraspT}{HTML}{EEF5FF}\definecolor{zGraspB}{HTML}{C6DFFF}
\definecolor{zBim}{HTML}{00AA4E}\definecolor{zBimD}{HTML}{007433}\definecolor{zBimT}{HTML}{ECF9EF}\definecolor{zBimB}{HTML}{BFE9C6}
\definecolor{zHand}{HTML}{E08700}\definecolor{zHandD}{HTML}{8A5100}\definecolor{zHandT}{HTML}{FFF3E6}\definecolor{zHandB}{HTML}{FBD4B0}
\definecolor{zHum}{HTML}{00A497}\definecolor{zHumD}{HTML}{007067}\definecolor{zHumT}{HTML}{E8FAF7}\definecolor{zHumB}{HTML}{ACEBE2}
\definecolor{zReal}{HTML}{4A54B4}\definecolor{zRealT}{HTML}{EEF0FF}
\definecolor{zOk}{HTML}{0E9F5A}\definecolor{zFail}{HTML}{D23A4B}
\definecolor{zKw}{HTML}{7AA8FF}\definecolor{zFn}{HTML}{5FE0B0}\definecolor{zNum}{HTML}{FFCB6B}
\definecolor{zStr}{HTML}{FFA07A}\definecolor{zCom}{HTML}{6F81A0}\definecolor{zTxt}{HTML}{D6DEEA}
\newcommand{\zlightcode}{\definecolor{zKw}{HTML}{1261F9}\definecolor{zFn}{HTML}{0A8F5E}\definecolor{zNum}{HTML}{C86A00}\definecolor{zCom}{HTML}{8A96A8}}

\newcommand{\zsf}{\fontfamily{phv}\selectfont}
\newcommand{\ztt}{\fontencoding{T1}\fontfamily{lmtt}\selectfont}
\newcommand{\zkw}[1]{\textcolor{zKw}{\textbf{#1}}}
\newcommand{\zfn}[1]{\textcolor{zFn}{#1}}
\newcommand{\znum}[1]{\textcolor{zNum}{#1}}
\newcommand{\zcom}[1]{\textcolor{zCom}{#1}}

\tikzset{
  zcard/.style={rounded corners=5pt, fill=white, draw=#1!35!white, line width=.5pt,
                blur shadow={shadow blur steps=6, shadow xshift=0pt, shadow yshift=-1.2pt, shadow opacity=18}},
  zchip/.style={rounded corners=2.2pt, fill=#1, text=white, font=\zsf\bfseries\scriptsize,
                inner xsep=4pt, inner ysep=2.2pt},
  zcode/.style={rounded corners=4pt, fill=zNight, draw=zNightLine, line width=.4pt,
                text=zTxt, font=\ztt\tiny, align=left, inner xsep=5pt, inner ysep=4pt,
                blur shadow={shadow blur steps=6, shadow yshift=-1.2pt, shadow opacity=25}},
  zarrow/.style={-{Stealth[length=4pt,width=4pt]}, line width=1.1pt, #1},
}

\definecolor{zDotR}{HTML}{FF5F57}\definecolor{zDotY}{HTML}{FEBC2E}\definecolor{zDotG}{HTML}{28C840}

\newcommand{\zseqframe}[6]{%
  \begin{scope}
    \clip[rounded corners=3pt] (#1,#2) rectangle ++(#3,#4);
    \node[inner sep=0, anchor=south west] at (#1,#2) {\includegraphics[width=#3,height=#4]{#5}};
    \node[anchor=south west, inner xsep=2.4pt, inner ysep=1.4pt, rounded corners=1.6pt,
          fill=black, fill opacity=.55, text opacity=1, text=white, font=\zsf\fontsize{5.6}{6}\selectfont]
          at ($(#1,#2)+(2.5pt,2.5pt)$) {#6};
  \end{scope}
  \draw[white, line width=.6pt, rounded corners=3pt] (#1,#2) rectangle ++(#3,#4);}

\newlength{\zTab}\newlength{\zGap}\newlength{\zFW}\newlength{\zFH}
\newcommand{\zseqsetup}[1]{%
  \setlength{\zTab}{0.30in}\setlength{\zGap}{2.2pt}%
  \setlength{\zFW}{\dimexpr(\textwidth-\zTab-#1\zGap)/#1\relax}%
  \setlength{\zFH}{0.6667\zFW}}
\newcommand{\zseqrow}[7]{%
  \pgfmathsetlengthmacro{\zy}{-(#1)*(\zFH+2.2*\zGap)}%
  \fill[#3, rounded corners=3pt] (0,\zy) rectangle ++(\zTab-\zGap,\zFH);
  \fill[#2, rounded corners=1pt] (0,\zy) rectangle ++(2.2pt,\zFH);
  \node[rotate=90, anchor=center, align=center, text=#2!80!black, font=\zsf\bfseries\fontsize{6.2}{7}\selectfont]
       at ($(0.5\zTab+0.5pt,\zy)+(0,0.5\zFH)$) {#4\\[-1pt]{\mdseries\fontsize{5.2}{6}\selectfont\color{zMuted}#5}};
  \foreach \zt [count=\zi] in {#7} {%
    \pgfmathsetlengthmacro{\zx}{\zTab+(\zi-1)*(\zFW+\zGap)}%
    \zseqframe{\zx}{\zy}{\zFW}{\zFH}{#6_\zi}{$t=\zt$\,s}%
  }}
\newcommand{\zseqtimeaxis}{%
  \draw[zarrow=zMuted!70, line width=.6pt] (\zTab,\zFH+4pt) -- (\textwidth,\zFH+4pt)
     node[pos=0.5, fill=white, inner xsep=3pt, inner ysep=0pt, text=zMuted, font=\zsf\fontsize{5.6}{6}\selectfont] {time};}

\newcommand{\ours}{\textbf{AGenCode}}
\usepackage[bookmarks=true,hidelinks]{hyperref}
\hypersetup{pdftitle={AGenCode: Agents Synthesize Generalizable Low-Level Code Policies for Dexterous Manipulation and Humanoid Control}}

\begin{document}
\title{\texorpdfstring{\ours}{AGenCode}: \textbf{A}gents Synthesize \textbf{Gen}eralizable Low-Level \textbf{Code} Policies for Dexterous Manipulation and Humanoid Control}
\newif\ifanon\anonfalse
\ifanon
\author{Author Names Omitted for Anonymous Review. Paper-ID 2870}
\else
\author{\IEEEauthorblockN{Zixuan Liu\textsuperscript{1},
Mingkai Jia\textsuperscript{2},
Ziyue Zhu\textsuperscript{2},
Lizhi Bi\textsuperscript{2},
Rui Wang\textsuperscript{2},
Jinlin Wang\textsuperscript{2},
Qixin Zeng\textsuperscript{1},
Lin Shao\textsuperscript{1,2}}
\IEEEauthorblockA{\textsuperscript{1}National University of Singapore\qquad
\textsuperscript{2}RoboScience\\[2pt]
{\large\bfseries\href{https://agencodeweb.github.io/}{\textcolor[HTML]{1261F9}{https://agencodeweb.github.io}}}\vspace*{-12pt}}}
\fi
\IEEEoverridecommandlockouts
\IEEEaftertitletext{
\newcommand{\zrender}[4]{%
  \node[inner sep=0, anchor=south] at (#1,#2-1.5) {\includegraphics[height=#3]{#4}};}
\newcommand{\ztask}[9]{%
  \begin{scope}[shift={(#1,#2)}]
    \fill[zcard=#3] (0,0) rectangle (254,130);
    \begin{scope}
      \clip[rounded corners=5pt] (0,0) rectangle (254,130);
      \shade[top color=#5, bottom color=white] (0,30) rectangle (254,130);
      \fill[#3] (0,128.4) rectangle (254,130);
      \fill[#3, opacity=.06] (254,130) circle (60pt);
    \end{scope}
    \node[anchor=north west, text=#4, font=\zsf\bfseries\itshape\fontsize{9}{10}\selectfont] at (8,124) {#6};
    \node[anchor=north east, rounded corners=3.5pt, fill=white, draw=#3!55!white, line width=.5pt,
          inner xsep=4.5pt, inner ysep=2pt, text=#4, font=\zsf\fontsize{5.4}{6}\selectfont] at (247,123.5) {#7};
    \foreach \k [evaluate=\k as \cx using 8+(\k-.5)*59.5] in {1,2,3,4}
      \zrender{\cx}{\zGround}{#9}{figures/teaser/#8_\k};
    \node[anchor=south west, minimum width=238pt, minimum height=21pt, inner sep=0pt,
          rounded corners=4pt, fill=white, draw=#3!40!white, line width=.5pt] (code) at (8,7) {};
    \begin{scope}
      \clip[rounded corners=4pt] (code.south west) rectangle (code.north east);
      \fill[#5] (code.south west) rectangle ([xshift=15pt]code.north west);
      \draw[#3!40!white, line width=.5pt] ([xshift=15pt]code.south west) -- ([xshift=15pt]code.north west);
    \end{scope}
    \draw[#3!40!white, line width=.5pt, rounded corners=4pt] (code.south west) rectangle (code.north east);
    \fill[zDotR] ($(code.north west)+(4.1pt,-5pt)$) circle (1.1pt);
    \fill[zDotY] ($(code.north west)+(7.5pt,-5pt)$) circle (1.1pt);
    \fill[zDotG] ($(code.north west)+(10.9pt,-5pt)$) circle (1.1pt);
    \begingroup\zlightcode
    \node[anchor=north west, inner sep=0pt, align=left, text=zInk, font=\ztt\fontsize{5.2}{6.1}\selectfont]
         at ($(code.north west)+(20pt,-2.6pt)$) {\zCode};\endgroup
  \end{scope}}

\def\zGround{36}
\begin{minipage}{\textwidth}
\centering
\begin{tikzpicture}[x=1pt,y=1pt]
\def\zCode{dz = objc[\znum{2}] - self.lift\_obj[\znum{2}]\\
\zkw{if} dz > \znum{0.01}: target[:\znum{2}] = self.\zfn{xy\_correct}(prev, objc)}
\ztask{0}{142}{zGrasp}{zGraspD}{zGraspT}{Dexterous grasping}{\textbf{98.95\%} held-out SR}{grasp}{58pt}
\def\zCode{err = P['f\_des'] - \znum{0.5}*(self.fx['right'] + self.fx['left'])\\
d = \zfn{float}(np.\zfn{clip}(self.depth['right'] + P['k\_f']*err, \znum{0.0}, P['depth\_max']))}
\ztask{262}{142}{zBim}{zBimD}{zBimT}{Bimanual lifting}{\textbf{97.19\%} held-out SR}{bimanual}{52pt}
\def\zCode{cap = p['mu\_tff'][:, \zkw{None}] * mu[:, \zkw{None}] * Nn\\
Tt = torch.\zfn{maximum}(torch.\zfn{minimum}(Tt, cap), -cap) * pf\_}
\def\zGround{44}
\ztask{0}{0}{zHand}{zHandD}{zHandT}{In-hand manipulation}{\textbf{94.4\%} held-out SR (avg.)}{inhand}{51pt}
\def\zGround{36}
\def\zCode{dmax *= self.gov\\
self.q\_up += np.\zfn{clip}(tgt\_up - self.q\_up, -dmax, dmax)}
\ztask{262}{0}{zHum}{zHumD}{zHumT}{Humanoid control}{\textbf{100\%}\,/\,\textbf{71\%} held-out SR}{humanoid}{70pt}
\end{tikzpicture}
\makeatletter\def\@captype{figure}\makeatother
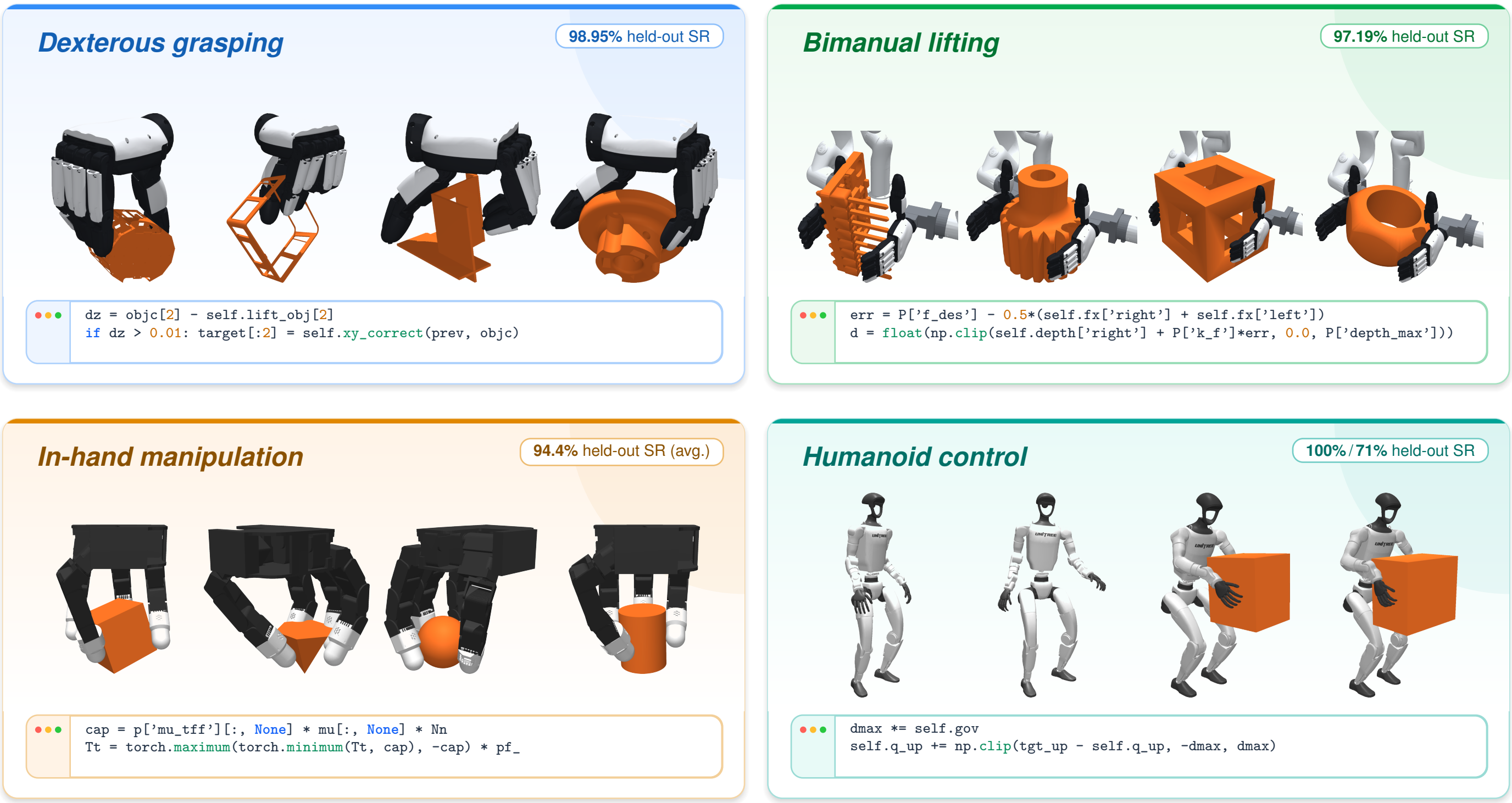
\caption{Code policies synthesized by \ours{} for dexterous grasping, bimanual lifting, in-hand manipulation, and humanoid
control, each with a source excerpt and its held-out success rate (humanoid control: motion tracking / box carrying).}
\label{fig:teaser}
\end{minipage}
\par\vspace{\baselineskip}
}
\maketitle

\begin{abstract}
Learning policies for dexterous manipulation and humanoid control requires collecting representative data and tuning training procedures, both of which are challenging in high-dimensional state and action spaces. Recent advances in vision–language models (VLMs) suggest a different approach to policy learning. Can VLM-based coding agents synthesize non-neural closed-loop policies that generalize to
unseen task instances? We present \ours{}, a framework for synthesizing code policies through agent-driven development. Given a task, agents generate candidate policy scripts, execute them on training instances, and revise the code based on execution feedback, with access to web search and collaboration. The resulting scripts implement closed-loop policies that map robot observations to actions. We evaluate the resulting frozen policies on held-out test instances of five tasks spanning dexterous manipulation and humanoid control: dexterous grasping, bimanual lifting, in-hand manipulation, and two humanoid control tasks (motion tracking and box carrying). The synthesized code policies achieve promising performance across all five tasks in simulation, with real-world experiments on selected tasks further demonstrating their practical effectiveness.
\end{abstract}
\IEEEpeerreviewmaketitle

\section{Introduction}

Learning policies for dexterous manipulation and humanoid 
control requires representative data and suitable training 
procedures~\citep{Wan_2023_ICCV,pmlr-v205-qi23a,peng2018deepmimicexampleguideddeepreinforcement}. 
In high-dimensional state and action spaces, low-level policies 
must accommodate unfamiliar object geometries, initial conditions, 
and contact dynamics. This requires both a suitable policy 
representation and a training process that exposes and corrects 
failures.

Coding agents suggest another route to constructing 
such policies: generating executable 
programs~\citep{liang2023codepolicieslanguagemodel,pmlr-v235-mu24a}
and improving them through execution 
feedback~\citep{lu2026aspireagenticskillsdiscovery,huang2026scalingonlineexplorationrobot}.
A policy script can combine geometric reasoning, numerical 
optimization, and feedback control to map robot observations 
to actions. Prior work has demonstrated programs that execute 
closed-loop control without online code 
editing~\citep{elmaaroufi2026rhocodingagentsecretly,ruan2026pyruadexlearningprogrammaticpolicies}.
We ask:
\emph{Can VLM-based coding agents synthesize non-neural closed-loop 
policies that generalize to unseen task instances?}

We present \ours{}, a framework that delegates low-level code policy development to agents with access to execution feedback, web search, and collaboration. Agents are provided with task interfaces, simulator code,
assets, and training instances. Given a task, agents can search the web for
relevant robotics methods and leverage the acquired knowledge
to inform policy synthesis. Multiple agents collaboratively
generate, evaluate, and iteratively refine candidate code
policies based on execution feedback. The agents determine 
both the policy design and the development process, including 
analysis tools, experiments, and policy revisions. We specify 
the task and resource limits and independently evaluate the 
resulting frozen code policies on held-out test instances, 
without language-model queries or test-time code modification. Through experiments across five tasks, including dexterous 
grasping, bimanual lifting, in-hand manipulation, and two humanoid 
control tasks (motion tracking and box carrying), we investigate the generalization capability of synthesized code policies (H1)
and their competitiveness against neural policy baselines (H2).
Our results demonstrate strong 
generalization to unseen task instances and suggest that 
code policies can achieve competitive performance against 
neural policy baselines across several evaluated tasks. Real-world experiments on selected tasks further
demonstrate the practical effectiveness of the synthesized
code policies. 
These findings highlight the potential of agent-driven 
code policy synthesis as a promising complement to neural
policy learning for robot policy acquisition.

\section{Related Work}
\subsection{Language-Model-Generated Robot Policies}
Language models generate reactive robot programs from perception and
control interfaces~\citep{liang2023codepolicieslanguagemodel,pmlr-v235-mu24a},
whose capabilities depend on available primitives and pretrained
policies~\citep{fu2026capxframeworkbenchmarkingimproving,choi2026hugollmswholebodypolicy}.
Reusable graphs and relational programs accommodate scene
variation~\citep{chen2026gapgraphaspolicymultiagentselflearning,liu2026rapidrobotagenticprogramming},
while repository search and parallel refinement produce frozen programs,
including dexterous policies compared with neural
baselines~\citep{elmaaroufi2026rhocodingagentsecretly,ruan2026pyruadexlearningprogrammaticpolicies}.
Other systems retain online reasoning to orchestrate modules and learned
primitives~\citep{bagherieh2026agenticmanipulationpolicies,shi2026maestroorchestratingroboticsmodules,zhang2026harnessvlasteeringfrozen}.

Our work focuses on the synthesis of generalizable code policies
that can directly handle unseen task instances with both code
and parameters frozen, without test-time language-model queries
or policy modification.

\subsection{Agentic Policy Development and Self-Improvement}
Language models automate reward and domain-randomization design for neural
training~\citep{ma2024eurekahumanlevelrewarddesign,Ma-RSS-24}.
Coding agents use execution feedback for autonomous experimentation,
program repair, and skill
acquisition~\citep{xiao2026enpireagenticrobotpolicy,lu2026aspireagenticskillsdiscovery,huang2026scalingonlineexplorationrobot},
including physical exploration and simulation
practice~\citep{wang2026pyruarealrobotexplorationadaptive,wang2026reconstructpracticerealguided}.
Rather than prescribing a specific policy development workflow
or self-improvement mechanism, we delegate these decisions to
the agents themselves, allowing them to autonomously organize
their development process. Our results demonstrate that such
an open-ended approach can yield generalizable and competitive
code policies.

\subsection{Neural Policies for Dexterous Manipulation and Humanoid Control}
Structured learning and exploration enable neural grasping, singulation,
and contact-rich manipulation~\citep{Wan_2023_ICCV,11282959,liu2026contactexplorercontactcoverageguidedexploration}.
Geometry-conditioned grasp synthesis provides another
approach~\citep{pmlr-v270-zhang25j,fei2026trograspcrossembodimentdexterous},
whose comparison with closed-loop policies depends on the execution stack.

Rapid adaptation supports in-hand manipulation across object
properties~\citep{pmlr-v205-qi23a}, while reference-motion learning
enables humanoid whole-body control~\citep{peng2018deepmimicexampleguideddeepreinforcement,liao2026supermimicscalinghumanoidwholebody}.
Our work investigates agent-driven code policy synthesis as
a complementary approach to neural policy learning,
demonstrating that synthesized code policies can match or
even outperform established neural policy baselines on
several manipulation tasks.

\newcommand{\zdevpanel}[4]{%
\begin{scope}[shift={(#1,0)}]
  \pgfmathsetmacro{\W}{252}\pgfmathsetmacro{\H}{196}
  \fill[zcard=#2, fill=white] (0,0) rectangle (\W,\H);
  \begin{scope}
    \clip[rounded corners=5pt] (0,0) rectangle (\W,\H);
    \fill[#4] (0,\H-27) rectangle (\W,\H);
    \fill[#2] (0,\H-1.6) rectangle (\W,\H);
  \end{scope}
  \node[zchip=#2, anchor=west] (chip) at (7,\H-13.5) {\zChip};
  \node[anchor=west, text=#3, font=\zsf\bfseries\small] at ($(chip.east)+(4,0.6)$) {\zTitle};
  \node[anchor=east, text=zMuted, font=\zsf\fontsize{5.4}{6}\selectfont, align=right] at (\W-7,\H-13) {\zSub};
  \node[anchor=west, text=zMuted, font=\zsf\bfseries\fontsize{5.2}{6}\selectfont] at (8,\H-36) {MAIN LOOP};
  \def\nw{48}\def\nh{22}
  \coordinate (c) at (60,\H-98);
  \foreach \i/\dx/\dy/\t in {1/-29/26/\zNa, 2/29/26/\zNb, 3/29/-26/\zNc, 4/-29/-26/\zNd} {
    \node[draw=#2!45!white, fill=#4, rounded corners=3.5pt, line width=.5pt,
          minimum width=46pt, minimum height=21pt, text width=43pt, align=center,
          font=\zsf\fontsize{5.6}{6.4}\selectfont, text=zInk]
          (n\i) at ($(c)+(\dx,\dy)$) {\t};
    \node[circle, fill=#2, text=white, inner sep=0pt, minimum size=8pt, font=\zsf\bfseries\fontsize{5}{5}\selectfont]
          at (n\i.north west) {\i};
  }
  \draw[zarrow=#2] (n1.east) to[bend left=40] (n2.west);
  \draw[zarrow=#2] (n2.south) to[bend left=40] (n3.north);
  \draw[zarrow=#2] (n3.west) to[bend left=40] (n4.east);
  \draw[zarrow=#2] (n4.north) to[bend left=40] (n1.south);
  \draw[#2!25!white, line width=.6pt, densely dotted] (c) circle (21pt);
  \node[circle, draw=#2, line width=.8pt, fill=white, minimum size=17pt, inner sep=0pt,
        font=\zsf\bfseries\fontsize{4.6}{5}\selectfont, text=#3, align=center] at (c) {agent};
  \node[anchor=north, text width=108pt, align=center, text=zMuted, font=\zsf\fontsize{5.2}{6.2}\selectfont]
       at (60,\H-139) {\zFoot};
  \draw[zLine, line width=.5pt] (122,10) -- (122,\H-32);
  \node[anchor=west, text=zMuted, font=\zsf\bfseries\fontsize{5.2}{6}\selectfont] at (129,\H-36) {DETAILS};
  \foreach \i/\txt/\ev [count=\k] in {1/\zDa/\zEa, 2/\zDb/\zEb, 3/\zDc/\zEc, 4/\zDd/\zEd} {
    \pgfmathsetmacro{\yy}{\H-45-(\k-1)*36}
    \node[circle, fill=#2, text=white, inner sep=0pt, minimum size=8pt, font=\zsf\bfseries\fontsize{5}{5}\selectfont]
          at (133,\yy-3) {\i};
    \node[anchor=north west, text width=104pt, font=\zsf\fontsize{5.4}{6.3}\selectfont, text=zInk, inner sep=0pt]
          (d\i) at (140,\yy) {\txt};
    \node[anchor=north west, inner xsep=2.5pt, inner ysep=1.4pt, rounded corners=1.6pt, fill=#4,
          draw=#2!35!white, line width=.4pt, text=#3, font=\ztt\fontsize{5}{5.6}\selectfont] at ($(d\i.south west)+(0,-1.8)$) {\ev};
  }
  \begingroup\zlightcode
  \node[anchor=south west, text width=100pt, font=\ztt\fontsize{5}{6}\selectfont, text=zInk,
        fill=white, draw=#2!40!white, line width=.5pt, rounded corners=3pt, inner xsep=5pt, inner ysep=3.5pt,
        path picture={\fill[#4] (path picture bounding box.south west) rectangle ([xshift=2.5pt]path picture bounding box.north west);}]
       at (7,8) {\zOut};\endgroup
\end{scope}}

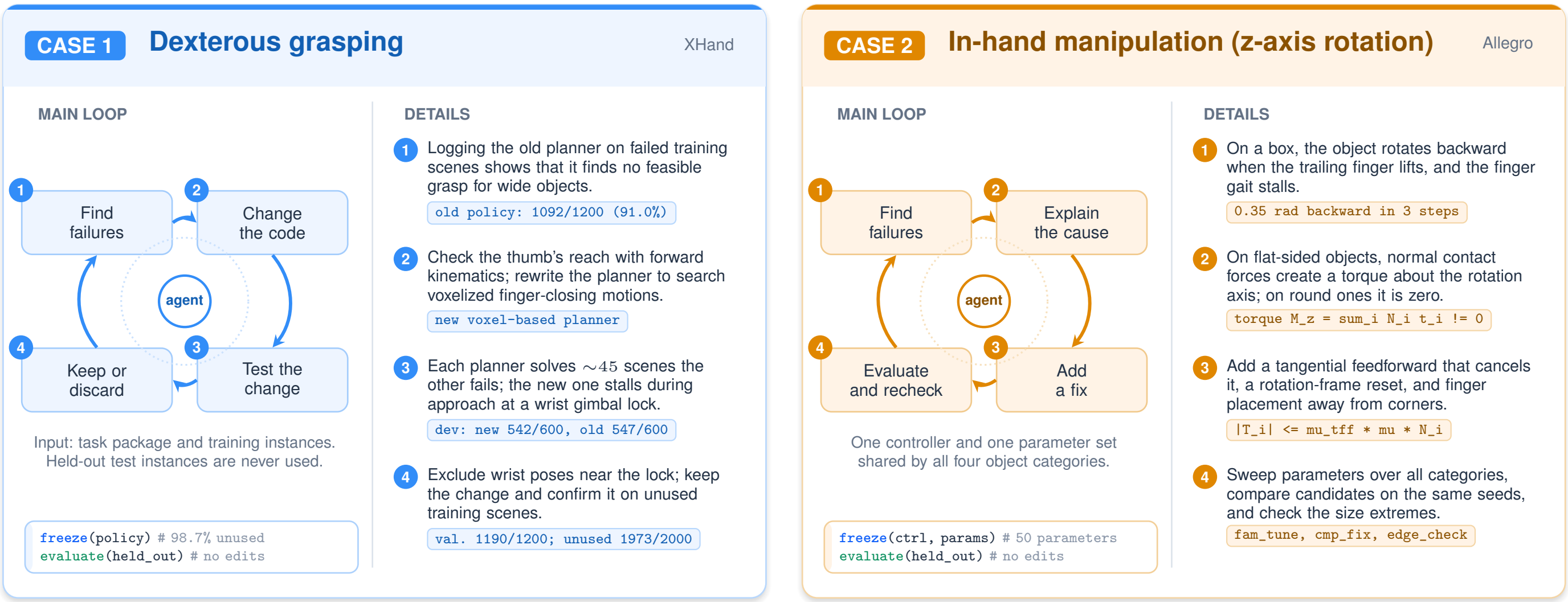
\begin{figure*}[!t]
\centering
\begin{tikzpicture}[x=1pt,y=1pt]
\def\zChip{CASE 1}\def\zTitle{Dexterous grasping}
\def\zSub{XHand}
\def\zNa{Find\\failures}\def\zNb{Change\\the code}\def\zNc{Test the\\change}\def\zNd{Keep or\\discard}
\def\zFoot{Input: task package and training instances. Held-out test instances are never used.}
\def\zDa{Logging the old planner on failed training scenes shows that it finds no feasible grasp for wide objects.}
\def\zEa{old policy: 1092/1200 (91.0\%)}
\def\zDb{Check the thumb's reach with forward kinematics; rewrite the planner to search voxelized finger-closing motions.}
\def\zEb{new voxel-based planner}
\def\zDc{Each planner solves ${\sim}45$ scenes the other fails; the new one stalls during approach at a wrist gimbal lock.}
\def\zEc{dev: new 542/600, old 547/600}
\def\zDd{Exclude wrist poses near the lock; keep the change and confirm it on unused training scenes.}
\def\zEd{val. 1190/1200; unused 1973/2000}
\def\zOut{\zkw{freeze}(policy) \zcom{\# 98.7\% unused}\\\zfn{evaluate}(held\_out) \zcom{\# no edits}}
\zdevpanel{0}{zGrasp}{zGraspD}{zGraspT}
\def\zChip{CASE 2}\def\zTitle{In-hand manipulation (z-axis rotation)}
\def\zSub{Allegro}
\def\zNa{Find\\failures}\def\zNb{Explain\\the cause}\def\zNc{Add\\a fix}\def\zNd{Evaluate\\and recheck}
\def\zFoot{One controller and one parameter set shared by all four object categories.}
\def\zDa{On a box, the object rotates backward when the trailing finger lifts, and the finger gait stalls.}
\def\zEa{0.35 rad backward in 3 steps}
\def\zDb{On flat-sided objects, normal contact forces create a torque about the rotation axis; on round ones it is zero.}
\def\zEb{torque M\_z = sum\_i N\_i t\_i != 0}
\def\zDc{Add a tangential feedforward that cancels it, a rotation-frame reset, and finger placement away from corners.}
\def\zEc{|T\_i| <= mu\_tff * mu * N\_i}
\def\zDd{Sweep parameters over all categories, compare candidates on the same seeds, and check the size extremes.}
\def\zEd{fam\_tune, cmp\_fix, edge\_check}
\def\zOut{\zkw{freeze}(ctrl, params) \zcom{\# 50 parameters}\\\zfn{evaluate}(held\_out) \zcom{\# no edits}}
\zdevpanel{264}{zHand}{zHandD}{zHandT}
\end{tikzpicture}
\caption{How the agents developed the code policies for dexterous grasping with the XHand (\emph{Case~1}) and
in-hand manipulation (rotation about the $z$-axis) with the Allegro hand (\emph{Case~2}). Each panel shows the loop the agents
followed (left) and what happened at each step (right). Validation subsets are drawn from the training instances;
held-out test instances are never used during development.}
\label{fig:dev-process}
\end{figure*}

\section{Problem Formulation and Hypotheses}
\label{sec:problem}
For each task, we specify the observation and action spaces,
the robot configuration $c$, the performance metric $J$, a set of training instances
$D_{\mathrm{train}}$, and an independent set of held-out test instances $D_{\mathrm{test}}$.
Given the task package and a development budget, the agents synthesize a program
$p$ that implements the closed-loop policy
\begin{equation}
    (a_t,z_{t+1})=\pi_p(o_t,z_t;c),
\end{equation}
where $o_t$ is the observation, $a_t$ is the action, and $z_t$ is the policy's internal state at time $t$. The contents of $z_t$ are task-specific; for example, it may store
the current control phase, an observation history, or intermediate
planning results across control steps.
It is maintained and updated by the policy itself,
without requiring additional information from the environment. During development, the agents may revise the program, for example, by adding control rules or tuning parameters with numerical optimization. At test time, the code policy maps observations to actions without a neural policy or language-model queries. Task-specific perception may use pretrained models, such as SAM2~\cite{ravi2024sam2}.

We evaluate generalization within each task by running the same frozen program on $D_{\mathrm{test}}$, with its code and parameters fixed. The program can still respond to observations, update its internal state, and replan during execution. The held-out instances differ from the training instances in task-specific ways, for example in scene, object identity, initial conditions, reference motion, or dynamics.

\paragraph{H1: Generalization of code policies}
Agent-synthesized code policies achieve strong task
performance on held-out instances not encountered during development,
without test-time code modification or parameter tuning.

\paragraph{H2: Competitiveness of code policies}
Across a diverse set of low-level manipulation tasks, code policies synthesized by agents based on \emph{current-generation VLMs} match or outperform neural policy baselines on held-out task instances under matched observation
and action interfaces.
Section~\ref{sec:evaluation} specifies the comparisons and evaluation
criteria.

\section{Method}
\label{sec:method}
\ours{} is a framework that delegates policy design and development
to coding agents. We define the task, set the resource budget, and
evaluate the frozen policy independently. The agents choose how to
design, test, and refine the code policy.
In all experiments, the agents are Claude Code instances running Claude Opus 5.5~\citep{anthropic2026claudeopus55} at high reasoning effort.

\subsection{Development Protocol}
\paragraph{Prompt and task resources}
We used the following prompt template in the experiments.
\begin{quote}
\small\ttfamily
You are a scripted system0 writer. You can use \{num\_agents\} agents for development.
Do not use neural networks. Write a closed-loop scripted policy that can generalize across task instances [objects, scenes, environments, robot embodiments].
Read the task information and environment code at \{taskcode\_path\}.
You can launch parallel simulation environments to obtain development feedback. You have network access and are encouraged to search online for relevant research papers and open-source code repositories.
\end{quote}
The task package specifies the objectives,
observation and action interfaces, initialization and termination conditions,
control frequency, and program entry points. It also provides the simulator, the performance metric, and assets. The package may also provide task-specific inputs. For example, grasping and in-hand manipulation both use object geometry, and in-hand manipulation additionally requires a target rotation axis. The humanoid control tasks use reference motions. We provide neither a solution policy nor
a pretrained policy and leave the policy architecture, optimizer,
agent roles, and development schedule unspecified.

\paragraph{Tools and autonomy}
Agents can inspect files, execute code, run simulations in parallel, and
build their own development tools. They may also collaborate and
consult online sources. The task package is read-only. Agents draw any validation subsets from
$D_{\mathrm{train}}$, and the held-out test instances and results are
inaccessible throughout development. We manage the resource budget,
freeze the selected policy, and conduct the independent evaluation.
The agents design and revise the code policy.

\paragraph{Stopping and policy selection}
Under the current protocol, agents stop when the performance metric
plateaus or the API cost limit is reached. The metric is measured on the
training instances or, in some tasks, on a validation subset the agents
draw from them. We freeze the best-performing policy and evaluate it on
the held-out test set. The test set is not used for stopping
or policy selection.

\begin{table*}[!t]
\centering
\footnotesize
\setlength{\tabcolsep}{4pt}
\renewcommand{\arraystretch}{1.12}
\caption{Inputs and outputs of the frozen code policies in simulation. Initialization inputs include task-specific geometry, physical parameters, and reference motions where used.}
\label{tab:policy-interfaces}
\begin{tabularx}{\textwidth}{@{}>{\raggedright\arraybackslash}p{0.14\textwidth}>{\raggedright\arraybackslash}X>{\raggedright\arraybackslash}X>{\raggedright\arraybackslash}p{0.16\textwidth}@{}}
\toprule[0.8pt]
Task & Per-step inputs & Initialization inputs & Outputs \\
\midrule[0.4pt]
Dexterous grasping & Joint positions; object and environment point clouds; previous targets; step index. & Robot model files and configurations. & 18-D absolute joint targets \\
\addlinespace[4pt]
Bimanual lifting & Joint positions and velocities; object point cloud; previous targets; step index. & Robot model files and configurations. & 38-D absolute joint targets \\
\addlinespace[4pt]
In-hand manipulation & Joint positions and current targets; object pose; hand-link poses; fingertip-link contact forces; step index. & Robot model files and configurations; object convex-hull geometry; rotation axis; object mass and friction; joint P gains. & 16-D joint target increments \\
\addlinespace[4pt]
LAFAN1 motion tracking & Full simulator state, including robot pose, joint states, velocities, current controls, and solver warm-start; reference frame; encoder biases. & Robot model files and configurations; randomized physical parameters; full reference motion, including future frames. & 29-D absolute joint targets \\
\addlinespace[4pt]
Box carrying & Motion-tracking inputs plus box pose and velocities and box reference state. & Robot model files and configurations; randomized physical parameters; box geometry and mass; full robot and box reference motions. & 29-D absolute joint targets \\
\bottomrule[0.8pt]
\end{tabularx}
\end{table*}

\subsection{Dexterous Grasping Case Study}
\label{sec:grasping_case_study}

We examine the development process and the resulting code policy
for dexterous grasping with the XHand, based on the generated
policy scripts, simulation records, and tool-use logs. The
observation space includes hand states and scene geometry,
while the action space comprises wrist and finger joint targets,
together with task-defined phase labels.

\subsubsection{Agent-Driven Development Process}
We use multiple agents to develop the code policies.
During development, the agents built their own
tools for simulation, performance analysis, and kinematic
inspection, and evaluated candidate code policies on common
subsets of the training set, progressively expanding to larger
subsets while tracking different policy versions. They used the
task-defined performance metric and execution feedback to identify
failure modes, including unsuccessful lifting, loss of grasp,
excessive object displacement, and collisions, and iteratively
refined the code policies, including failure recovery mechanisms
that were further checked for unintended behaviors such as
additional collisions.

Figure~\ref{fig:dev-process} (Case~1) illustrates one iteration of this
loop in the development run evaluated in Table~\ref{tab:dexterous-grasping}.
The previous candidate succeeded on 91.0\% of a 1,200-scene validation
subset drawn from the training instances. By logging the outputs of its
grasp planner on the failed scenes, the agent found that the planner
could not find any feasible grasp for wide objects. The agent then
examined the reach of the thumb using forward kinematics and rewrote the
planner to search over finger-closing motions represented as voxel
grids, checking the new grasp plans offline before simulating them.
On a separate 600-scene validation subset, the new and previous planners each
succeeded on about 45 scenes where the other failed. The failures of
the new planner occurred while the hand approached the object, when the
wrist reached a gimbal-lock configuration. After the agent excluded
wrist orientations near this configuration, validation success rose to
99.2\% (1,190/1,200). Before freezing the policy, the agent confirmed
this result on 2,000 training instances not used in earlier
iterations (98.65\%).

\subsubsection{Synthesized Closed-loop Dexterous Grasping Policy}
The resulting code policy plans a grasp from the observed object point
cloud and then executes it in closed loop. To plan a grasp, it
precomputes voxelized occupancy grids of the space swept by the fingers
as they close, and uses them to evaluate candidate wrist poses together
with finger-closing motions. Each candidate is scored by how well the
fingers oppose each other across the object, how evenly the contacts are
distributed, how far the grasp is from the object center, and how much
collision clearance it keeps.

During execution, the controller proceeds through five phases: approach,
closing, squeezing, lifting, and holding. It maintains an internal state
across these phases, adjusts the hand motion based on incoming
observations, and replans the grasp when needed. The policy is frozen
before evaluation on the held-out test set, and neither its code nor its
parameters are changed afterward.

\subsection{In-Hand Manipulation Case Study}
\label{sec:inhand_case_study}
In-hand manipulation requires continuous contact control rather than a
single planned grasp. Figure~\ref{fig:dev-process} (Case~2) summarizes
its development.

\subsubsection{Agent-Driven Development Process}
The agents initially developed a finger gait for cylindrical objects, in
which three fingers support and rotate the object while the fourth
repositions in free space. They then generalized the gait to arbitrary
convex objects by replacing the circular locus of fingertip centers
with the offset surface of the object's convex hull. However, rollout
traces on boxes revealed a failure mode: when the trailing finger broke
contact, the object rotated backward by \(0.35\,\mathrm{rad}\) within
three control steps, stalling the gait. The agents traced this behavior
to the torque exerted by normal contact forces about the rotation axis
on polygonal cross-sections, which vanishes on circular ones.
To address this issue, they introduced three geometry-aware
modifications: a tangential feedforward term that compensates for this
torque subject to friction constraints, a mechanism that resets the
virtual rotation frame when the gait stalls, and a finger placement
strategy that avoids corners of the cross-section. All three
modifications vanish on circular cross-sections, preserving the
original behavior on spheres and cylinders.

To systematically evaluate and refine candidate policies, the agents
also developed tools to sweep parameter configurations across all four
object categories in batched simulation, categorize grasp failures
based on finger states immediately preceding object drops, compare
candidate policies under identical random seeds using a paired sign
test, and assess robustness at the extremes of each object size range
before freezing the final policy.

\subsubsection{Synthesized Closed-Loop In-Hand Manipulation Policy}
The resulting code policy consists of a single controller with a
shared set of 50 parameters across all four object categories.
At each control step, the controller advances the virtual rotation
only when a sufficient number of fingers support the object. It then
distributes normal forces among the fingers in contact, computes
tangential contact forces to drive the desired rotation subject to
friction-cone constraints, and maps the resulting fingertip forces
to joint targets through the contact Jacobian and damped inverse
kinematics.

Together, these case studies illustrate how agents autonomously
synthesize closed-loop code policies, diagnose failure modes from
execution feedback, and develop task-specific tools for systematic
policy evaluation and refinement, all without access to the held-out
test set or its evaluation results. Additional code examples and
analyses are available on the project website. As demonstrated in
Section~\ref{sec:evaluation}, the synthesized code policies generalize
well to unseen task instances and match or outperform neural network
policies on the evaluated manipulation tasks.

\section{Experiments}
\label{sec:evaluation}
In this section, we evaluate the performance of the synthesized code policies across a 
diverse set of dexterous manipulation and humanoid control tasks.

\begin{figure*}[!t]
\centering
\zseqsetup{5}%
\begin{tikzpicture}[x=1pt,y=1pt]
\zseqtimeaxis
\zseqrow{0}{zGrasp}{zGraspT}{Dexterous}{grasping}{figures/sim_sequences/grasp}{0.0,0.75,1.4,2.0,9.95}
\zseqrow{1}{zBim}{zBimT}{Bimanual}{lifting}{figures/sim_sequences/bimanual}{0.0,1.5,3.0,5.0,9.5}
\zseqrow{2}{zHand}{zHandT}{In-hand}{rotation}{figures/sim_sequences/inhand}{0.0,4.0,6.0,13.75,15.5}
\zseqrow{3}{zHum}{zHumT}{Motion}{tracking}{figures/sim_sequences/tracking}{0.0,2.5,5.0,7.5,9.9}
\zseqrow{4}{zHum}{zHumT}{Box}{carrying}{figures/sim_sequences/carry}{0.0,4.5,7.0,11.0,17.5}
\end{tikzpicture}
\caption{Frozen code policies executing held-out instances in simulation, one row per task.
From top: grasping and lifting an unseen object among fixed clutter with the XHand; bimanual lifting of an unseen rescaled object;
rotating a held-out cylinder about the $-z$ axis with the Allegro hand (a blue line drawn on the cylinder indicates its orientation); tracking an unseen LAFAN1 running motion; and lifting, carrying and placing a box
for an unseen reference motion with the Unitree G1; the reference motion is overlaid in light green. Times are simulation time from the start of the episode.}
\label{fig:sim-sequences}
\end{figure*}
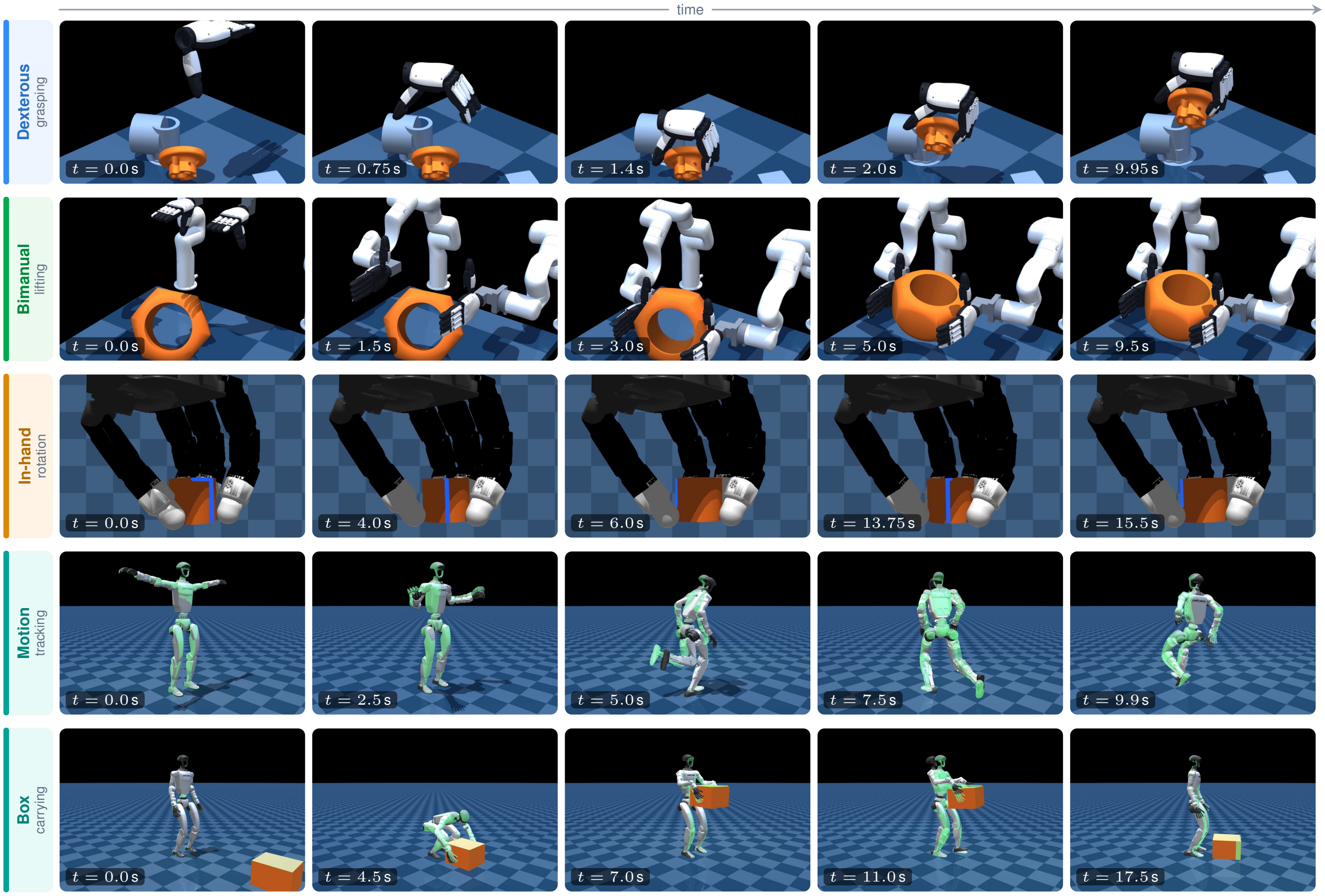

\pgfplotsset{
  zbar/.style={
    scale only axis, axis lines*=left, ymin=0, ymax=118, ytick={0,25,50,75,100},
    ymajorgrids, grid style={zLine, line width=.3pt},
    axis line style={zLine}, tick style={draw=none},
    tick label style={font=\zsf\fontsize{5.2}{6}\selectfont, text=zMuted},
    xticklabel style={font=\zsf\fontsize{5.6}{6.4}\selectfont, text=zInk, align=center},
    ybar, enlarge x limits=#1, xtick=data,
    /pgf/number format/assume math mode=true, /pgf/number format/fixed,
    nodes near coords, every node near coord/.append style={font=\zsf\bfseries\fontsize{5}{5}\selectfont, text=zInk},
    every axis plot/.append style={line width=.45pt},
  },
  zbcode/.style={top color=#1!72!white, bottom color=#1, draw=#1!90!black, line width=.4pt},
  zbnn/.style={fill=#1!22!white, draw=#1!70!white},
  zbref/.style={fill=white, draw=#1!70!white, pattern=north east lines, pattern color=#1!55!white},
}
\newcommand{\zpanel}[5]{%
  \fill[zcard=#3, fill=white] (#1,0) rectangle ++(#2,112);
  \begin{scope}\clip[rounded corners=5pt] (#1,0) rectangle ++(#2,112);
    \fill[#4] (#1,92) rectangle ++(#2,20); \fill[#3] (#1,110.4) rectangle ++(#2,1.6);\end{scope}
  \node[anchor=west, text=#3!75!black, font=\zsf\bfseries\fontsize{6.6}{7}\selectfont] at (#1+6,101.5) {#5};}

\begin{figure*}[!t]
\centering
\begin{tikzpicture}[x=1pt,y=1pt]
\node[anchor=east, font=\zsf\fontsize{5.8}{6}\selectfont, text=zInk] at (516,121) {%
  \tikz{\fill[zInk] (0,0) rectangle (6pt,6pt);}~Code policy (ours)\quad
  \tikz{\filldraw[fill=zInk!18, draw=zInk!60] (0,0) rectangle (6pt,6pt);}~Neural-network policy\quad
  \tikz{\draw[zInk!60, pattern=north east lines, pattern color=zInk!50] (0,0) rectangle (6pt,6pt);}~Open-loop reference};
\node[anchor=west, font=\zsf\bfseries\fontsize{6.2}{7}\selectfont, text=zMuted] at (0,121) {TEST SUCCESS RATE (\%)};
\zpanel{0}{112}{zGrasp}{zGraspT}{Dexterous grasping}
\zpanel{118}{84}{zBim}{zBimT}{Bimanual lifting}
\zpanel{208}{176}{zHand}{zHandT}{In-hand manipulation}
\zpanel{390}{126}{zHum}{zHumT}{Humanoid control}
\begin{axis}[zbar=0.28, at={(18pt,16pt)}, anchor=south west, width=88pt, height=66pt, bar width=13pt, bar shift=0pt,
  symbolic x coords={Ours,PPO,TROGrasp++}, xtick={Ours,PPO,TROGrasp++}]
  \addplot[zbcode=zGrasp] coordinates {(Ours,98.95)};
  \addplot[zbnn=zGrasp] coordinates {(PPO,96.92)};
  \addplot[zbref=zGrasp] coordinates {(TROGrasp++,84.74)};
\end{axis}
\begin{axis}[zbar=0.42, at={(136pt,16pt)}, anchor=south west, width=60pt, height=66pt, bar width=13pt, bar shift=0pt,
  symbolic x coords={Ours,PPO}, xtick={Ours,PPO}, yticklabels={}]
  \addplot[zbcode=zBim] coordinates {(Ours,97.19)};
  \addplot[zbnn=zBim] coordinates {(PPO,79.42)};
\end{axis}
\begin{axis}[zbar=0.12, at={(226pt,16pt)}, anchor=south west, width=152pt, height=66pt, bar width=8.5pt,
  symbolic x coords={Avg.,Sphere,Box,Cylinder,Pyramid}, yticklabels={},
  ybar=1.2pt, every node near coord/.append style={rotate=90, anchor=west, font=\zsf\bfseries\fontsize{4.6}{5}\selectfont}]
  \addplot[zbcode=zHand] coordinates {(Avg.,94.4) (Sphere,97.8) (Box,93.6) (Cylinder,92.7) (Pyramid,93.5)};
  \addplot[zbnn=zHand] coordinates {(Avg.,68.4) (Sphere,79.5) (Box,94.6) (Cylinder,99.5) (Pyramid,0.0)};
\end{axis}
\node[font=\zsf\fontsize{4.8}{5}\selectfont, text=zMuted, anchor=east] at (382,101.5) {vs.\ HORA};
\begin{axis}[zbar=0.38, at={(408pt,16pt)}, anchor=south west, width=102pt, height=66pt, bar width=12pt,
  symbolic x coords={LAFAN1 motion tracking,Box carrying}, yticklabels={}]
  \addplot[zbcode=zHum] coordinates {(LAFAN1 motion tracking,100) (Box carrying,71)};
  \addplot[zbnn=zHum] coordinates {(LAFAN1 motion tracking,96) (Box carrying,69)};
\end{axis}
\node[font=\zsf\fontsize{4.8}{5}\selectfont, text=zMuted, anchor=east] at (510,101.5) {vs.\ SuperMimic};
\node[anchor=north east, align=right, font=\zsf\fontsize{4.6}{5.4}\selectfont, text=zMuted] at (510,88) {MPKPE (cm): \textcolor{zHumD}{\textbf{4.79}} vs.\ 61.90 tracking\\\textcolor{zHumD}{\textbf{4.22}} vs.\ 5.13 carrying};
\end{tikzpicture}
\caption{Code policies versus neural-network policies on held-out test instances (success rate, \%; values from
Tables~\ref{tab:dexterous-grasping}--\ref{tab:humanoid}). Each panel uses the same training and test instances for
both methods. TROGrasp++ is an open-loop grasp-synthesis reference with a different execution protocol, not a
directly comparable baseline. HORA denotes the frozen stage-1 policies; SuperMimic is the humanoid baseline.}
\label{fig:code-vs-nn}
\end{figure*}
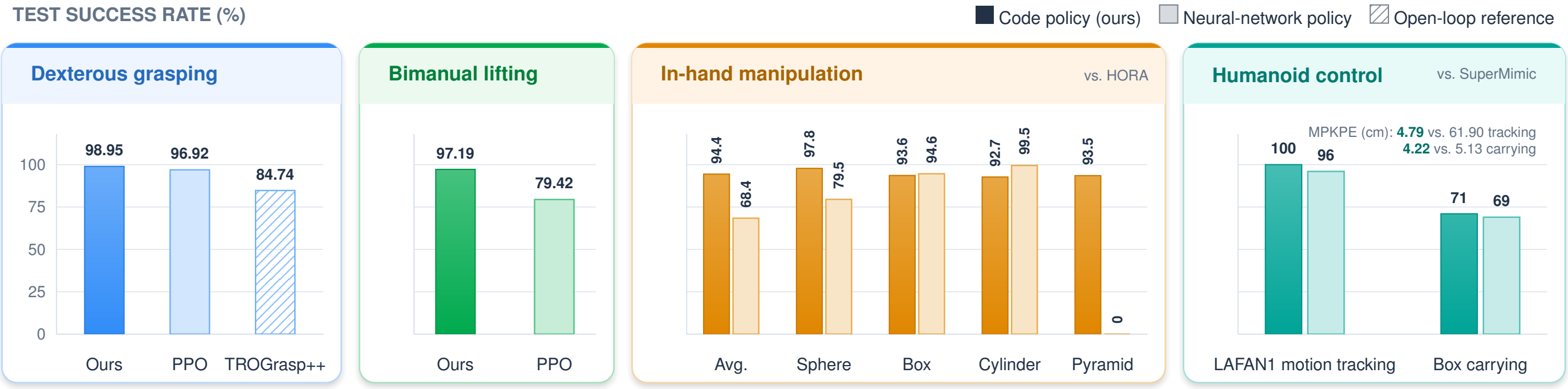

To evaluate H1, we assess the synthesized code policies on held-out test instances, keeping both the code and its parameters frozen. The training and test instances for each task are specified below. To evaluate H2, we compare the synthesized code policies against existing neural policy baselines across all evaluated tasks. Tables~\ref{tab:dexterous-grasping}--\ref{tab:humanoid} summarize the experimental results, where blue indicates our method, and bold highlights the best among directly comparable results. Success rate (SR) is defined as the percentage of evaluation episodes that satisfy the task-specific success criteria. Figure~\ref{fig:sim-sequences} shows a held-out execution for each task, and Figure~\ref{fig:code-vs-nn} summarizes the test-set comparisons with neural-network policies.

\subsection{Dexterous Grasping}

The task requires the XHand to grasp, lift, and retain an object. See Table~\ref{tab:policy-interfaces} for code policy inputs and outputs. Each task instance is defined by the object's geometry (including its metric size), initial pose, and surrounding environment. We use 8,489 training instances with XHand annotations from TROGrasp++~\cite{fei2026trograspcrossembodimentdexterous}. From the original 20,000 test instances, we filter out those containing objects geometrically identical to any training object. The resulting test set consists of 18,200 instances spanning 910 object assets. An episode is considered successful if the object is lifted by at least 3\,cm throughout the final one-second hold, with no more than 5\,cm of horizontal displacement and no disallowed collisions, as reported in TROGrasp++.

Our frozen code policy achieves a success rate of 98.55\% (8,366/8,489) on the training set and 98.95\% (18,009/18,200) on the held-out test set (Table~\ref{tab:dexterous-grasping}), demonstrating strong generalization to unseen task instances. Moreover, the synthesized code policy outperforms a closed-loop PPO~\citep{schulman2017proximalpolicyoptimizationalgorithms} baseline trained with the same observations and training instances on both the training and test sets. TROGrasp++ is included as an open-loop reference rather than a directly comparable baseline due to its different execution protocol.

\begin{table}[!t]
\centering
\small
\setlength{\tabcolsep}{3pt}
\renewcommand{\arraystretch}{1.18}
\caption{Dexterous grasping SR (\%). Training/test: 8,489/18,200 instances. TROGrasp++ uses a different open-loop protocol and is excluded from ranking.}
\label{tab:dexterous-grasping}
\begin{tabularx}{\columnwidth}{l*{2}{>{\centering\arraybackslash}X}}
\toprule[0.8pt]
Method & \shortstack{Training\\instances} & \shortstack{Test\\instances} \\
\midrule[0.4pt]
\shortstack[l]{TROGrasp++\\{\scriptsize open-loop}} & 81.46 & 84.74 \\
\shortstack[l]{PPO\\{\scriptsize closed-loop}} & 96.07 & 96.92 \\
\midrule[0.3pt]
\rowcolor{oursblue}
\shortstack[l]{\textbf{Ours}\\{\scriptsize closed-loop}} & \textbf{98.55} & \textbf{98.95} \\
\bottomrule[0.8pt]
\end{tabularx}
\end{table}

\subsection{Bimanual Lifting} Bimanual lifting requires two xArm7--XHand systems to coordinate their arm and hand movements to lift and stably support an object. See Table~\ref{tab:policy-interfaces} for code policy inputs and outputs. We rescale objects from TROGrasp++~\cite{fei2026trograspcrossembodimentdexterous} to have a longest dimension of 30\,cm, making them suitable for two-handed lifting. We retain 8,489 training instances and apply the same filtering procedure as dexterous grasping after rescaling, yielding 10,140 held-out test instances spanning 507 object assets from the original 20,000 instances. The success criteria follow those of dexterous grasping, with the additional requirement that the object maintain simultaneous contact with both hands for at least 80\% of the one-second holding phase.

As shown in Table~\ref{tab:bimanual-lifting}, the synthesized
code policy achieves success rates of $96.60\%$ on the training
set and $97.19\%$ (9,855/10,140) on the held-out test set,
demonstrating strong generalization to unseen task instances.
Under the same evaluation protocol, our code policy outperforms
a closed-loop PPO~\citep{schulman2017proximalpolicyoptimizationalgorithms} baseline with the same observations and training instances.

\begin{table}[!t]
\centering
\small
\setlength{\tabcolsep}{3pt}
\renewcommand{\arraystretch}{1.18}
\caption{Bimanual lifting SR (\%). Training/test: 8,489/10,140 instances.}
\label{tab:bimanual-lifting}
\begin{tabularx}{\columnwidth}{l*{2}{>{\centering\arraybackslash}X}}
\toprule[0.8pt]
Method & \shortstack{Training\\instances} & \shortstack{Test\\instances} \\
\midrule[0.4pt]
\shortstack[l]{PPO\\{\scriptsize closed-loop}} & 75.47 & 79.42 \\
\midrule[0.3pt]
\rowcolor{oursblue}
\shortstack[l]{\textbf{Ours}\\{\scriptsize closed-loop}} & \textbf{96.60} & \textbf{97.19} \\
\bottomrule[0.8pt]
\end{tabularx}
\end{table}

\begin{table*}[!t]
\centering
\scriptsize
\setlength{\tabcolsep}{1pt}
\renewcommand{\arraystretch}{1.18}
\caption{In-hand manipulation (z-axis rotation) on 4,096 held-out test instances, 1,024 per shape. HORA stage-1 policies are frozen and are trained and evaluated on the same instances as ours.}
\label{tab:inhand-rotation}
\begin{tabular*}{\textwidth}{@{\extracolsep{\fill}}l*{25}{c}@{}}
\toprule[0.8pt]
\multirow{2}{*}{Method} & \multicolumn{5}{c}{Sphere} & \multicolumn{5}{c}{Box} & \multicolumn{5}{c}{Cylinder} & \multicolumn{5}{c}{Pyramid} & \multicolumn{5}{c}{Avg.} \\
\cmidrule(lr){2-6}\cmidrule(lr){7-11}\cmidrule(lr){12-16}\cmidrule(lr){17-21}\cmidrule(lr){22-26}
 & \shortstack{SR\\$\uparrow$} & \shortstack{RotR\\$\uparrow$} & \shortstack{TTF\\$\uparrow$} & \shortstack{ObjVel\\$\downarrow$} & \shortstack{Torque\\$\downarrow$} & \shortstack{SR\\$\uparrow$} & \shortstack{RotR\\$\uparrow$} & \shortstack{TTF\\$\uparrow$} & \shortstack{ObjVel\\$\downarrow$} & \shortstack{Torque\\$\downarrow$} & \shortstack{SR\\$\uparrow$} & \shortstack{RotR\\$\uparrow$} & \shortstack{TTF\\$\uparrow$} & \shortstack{ObjVel\\$\downarrow$} & \shortstack{Torque\\$\downarrow$} & \shortstack{SR\\$\uparrow$} & \shortstack{RotR\\$\uparrow$} & \shortstack{TTF\\$\uparrow$} & \shortstack{ObjVel\\$\downarrow$} & \shortstack{Torque\\$\downarrow$} & \shortstack{SR\\$\uparrow$} & \shortstack{RotR\\$\uparrow$} & \shortstack{TTF\\$\uparrow$} & \shortstack{ObjVel\\$\downarrow$} & \shortstack{Torque\\$\downarrow$} \\
\midrule[0.4pt]
HORA stage-1 & 79.5 & \textbf{482.6} & 0.87 & 4.70 & \textbf{0.90} & \textbf{94.6} & \textbf{305.3} & 0.97 & 3.26 & \textbf{0.99} & \textbf{99.5} & \textbf{359.0} & \textbf{1.00} & 2.50 & \textbf{0.78} & 0.0 & 88.1 & 0.38 & 2.63 & \textbf{0.85} & 68.4 & \textbf{308.8} & 0.80 & 3.28 & \textbf{0.88} \\
\midrule[0.3pt]
\rowcolor{oursblue}
\textbf{Ours} & \textbf{97.8} & 188.4 & \textbf{0.99} & \textbf{1.05} & 1.24 & 93.6 & 106.9 & \textbf{0.98} & \textbf{1.15} & 1.45 & 92.7 & 166.4 & 0.99 & \textbf{1.09} & 1.30 & \textbf{93.5} & \textbf{143.9} & \textbf{0.98} & \textbf{1.12} & 1.44 & \textbf{94.4} & 151.4 & \textbf{0.99} & \textbf{1.10} & 1.36 \\
\bottomrule[0.8pt]
\end{tabular*}
\end{table*}

\begin{table*}[!t]
\centering
\footnotesize
\setlength{\tabcolsep}{2pt}
\renewcommand{\arraystretch}{1.18}
\caption{LAFAN1 motion tracking and box carrying. Training/test: 690/200 instances and 400/100 instances. SuperMimic policies are trained and evaluated on the same episodes as ours.}
\label{tab:humanoid}
\begin{tabularx}{\textwidth}{l*{8}{>{\centering\arraybackslash}X}}
\toprule[0.8pt]
\multirow{3}{*}{Method} & \multicolumn{4}{c}{LAFAN1 motion tracking} & \multicolumn{4}{c}{Box carrying} \\
\cmidrule(lr){2-5}\cmidrule(lr){6-9}
 & \multicolumn{2}{c}{Training instances} & \multicolumn{2}{c}{Test instances} & \multicolumn{2}{c}{Training instances} & \multicolumn{2}{c}{Test instances} \\
\cmidrule(lr){2-3}\cmidrule(lr){4-5}\cmidrule(lr){6-7}\cmidrule(lr){8-9}
 & SR $\uparrow$ & MPKPE $\downarrow$ & SR $\uparrow$ & MPKPE $\downarrow$ & SR $\uparrow$ & MPKPE $\downarrow$ & SR $\uparrow$ & MPKPE $\downarrow$ \\
\midrule[0.4pt]
SuperMimic & \textbf{100.0} & 11.78 & 96.0 & 61.90 & \textbf{86.75} & \textbf{3.79} & 69.00 & 5.13 \\
\midrule[0.3pt]
\rowcolor{oursblue}
\textbf{Ours} & \textbf{100.0} & \textbf{3.42} & \textbf{100.0} & \textbf{4.79} & 69.50 & 3.99 & \textbf{71.00} & \textbf{4.22} \\
\bottomrule[0.8pt]
\end{tabularx}
\end{table*}

\begin{figure*}[!t]
\centering
\zseqsetup{5}%
\begin{tikzpicture}[x=1pt,y=1pt]
\zseqtimeaxis
\zseqrow{0}{zGrasp}{zGraspT}{Duck toy}{\ding{51}\,success}{figures/real_world_grasping/O03}{1,7,10,13,16}
\zseqrow{1}{zGrasp}{zGraspT}{Bottle}{\ding{51}\,success}{figures/real_world_grasping/O32}{1,6,9,12,15}
\zseqrow{2}{zGrasp}{zGraspT}{Metal cup}{\ding{51}\,success}{figures/real_world_grasping/O39}{1,3,5,7,11}
\zseqrow{3}{zGrasp}{zGraspT}{Tub}{\ding{55}\,failure}{figures/real_world_grasping/O37}{2,10,17,23,28}
\end{tikzpicture}
\caption{Real-world grasping with the xArm7--XHand system. Each row shows successive frames from one attempt,
with time measured from the start of the clip. The first three rows show successful grasps; the last shows a grasp
followed by object loss.}
\label{fig:real-world-grasping}
\end{figure*}
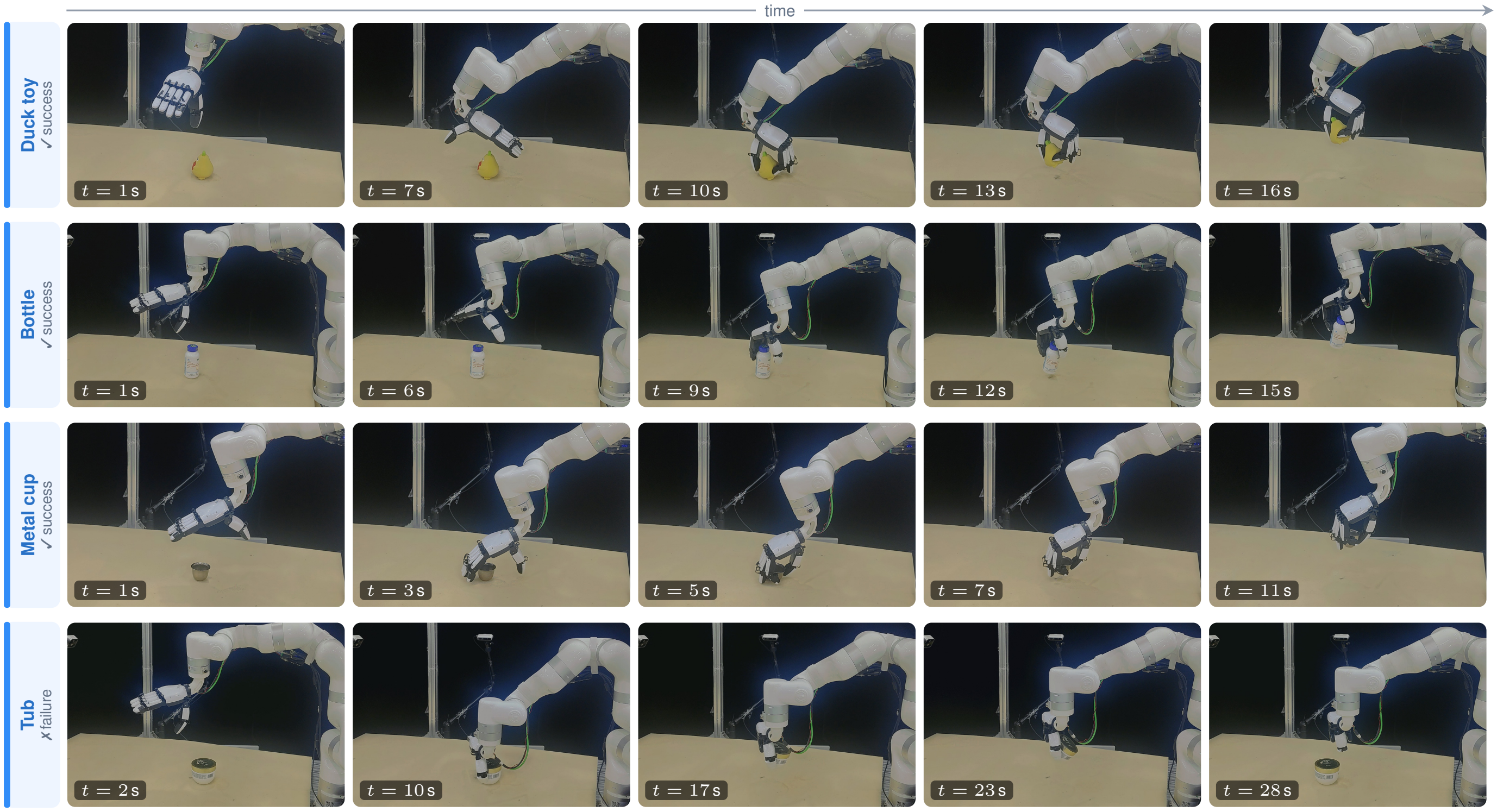

\begin{figure}[!t]
\centering
{\setlength{\textwidth}{\columnwidth}%
\zseqsetup{3}\setlength{\zFH}{0.5625\zFW}%
\begin{tikzpicture}[x=1pt,y=1pt]
\zseqtimeaxis
\zseqrow{0}{zBim}{zBimT}{Bimanual}{box}{figures/real_world_more/BIM3}{0,7,10}
\zseqrow{1}{zHand}{zHandT}{In-hand}{cylinder}{figures/real_world_more/CYLH3}{0,10,20}
\zseqrow{2}{zHand}{zHandT}{In-hand}{light bulb}{figures/real_world_more/BULB3}{0,10,20}
\end{tikzpicture}}
\caption{Real-world bimanual lifting (top) and in-hand manipulation (middle, bottom).}
\label{fig:real-world-more}
\end{figure}
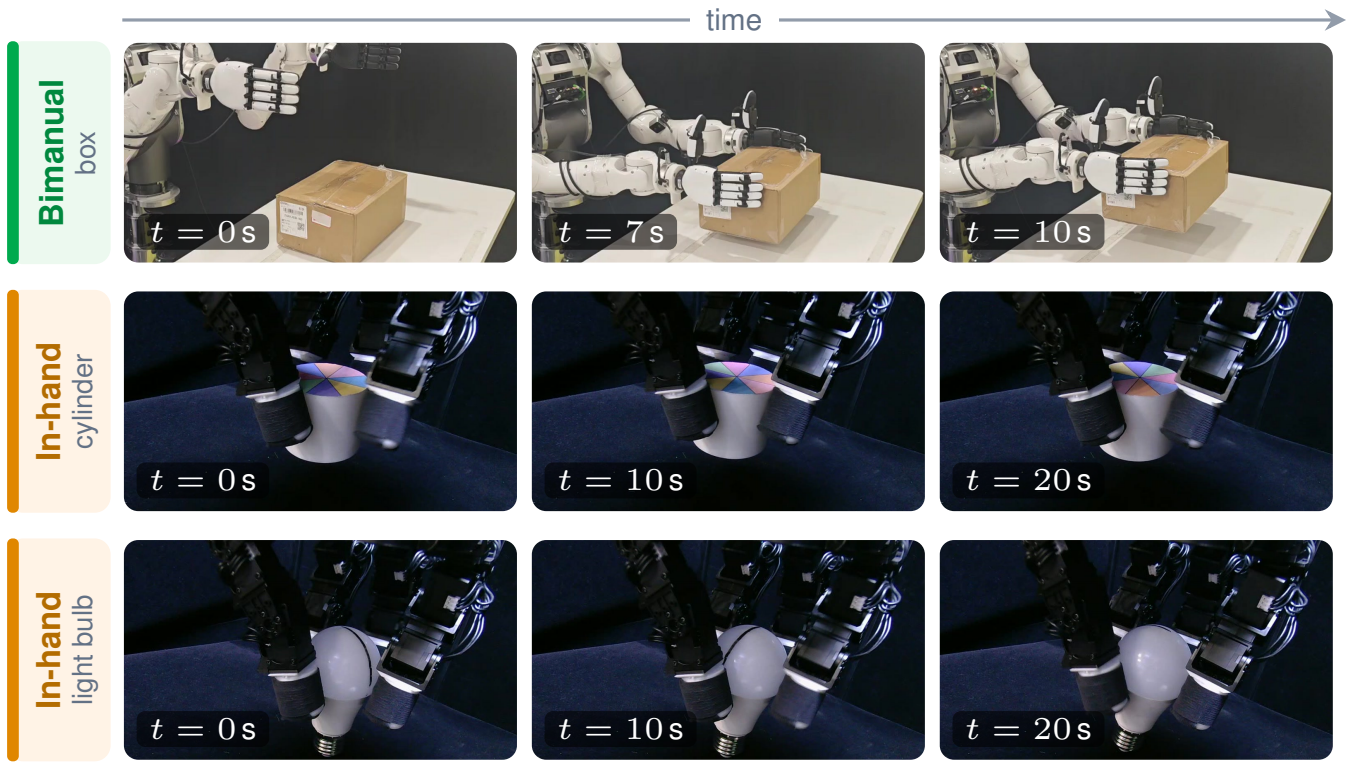

\subsection{In-Hand Manipulation}

In-hand manipulation is a highly dynamic task that requires
responsive feedback control, often considered a limitation of
code policies.

The task requires an Allegro hand to rotate objects about the
negative $z$-axis of the world frame. Additional qualitative
results for sphere rotation about the $x$- and $y$-axes are 
provided on our project website. See Table~\ref{tab:policy-interfaces} for code policy inputs and outputs. We consider four object
families: spheres, boxes, cylinders, and inverted pyramids.
Task instances vary in object size and shape within each category, as well as in the initial grasp configuration, with additional domain randomization of object mass and friction. We use 4,096 training instances and
4,096 held-out test instances, with 1,024 test instances per
object category.

Object geometries vary within each category: spheres have
diameters of 5--8\,cm, boxes have side lengths of 5--8\,cm,
cylinders have diameters of 5--8\,cm and heights of 5--9\,cm,
and pyramids have three to six base edges, base circumradii
of 3--4\,cm, and heights of 5--8\,cm.

Table~\ref{tab:inhand-rotation} compares our frozen code 
policy with frozen HORA policies~\citep{pmlr-v205-qi23a} 
on the same held-out test instances. We adopt the evaluation metrics from HORA,
including rotation reward (RotR), normalized time to fall
(TTF), mean object linear speed (ObjVel), and mean commanded
joint-torque $\ell_1$ norm (Torque).

Our code policy achieves higher success
rates on spheres and pyramids, while HORA performs better
on boxes and cylinders. Averaged across the four object families,
our policy achieves a success rate of $94.36\%$, compared to
$68.41\%$ for HORA. Our policy also exhibits longer object retention and lower
object linear velocities, suggesting more stable in-hand
manipulation, at the cost of generally slower rotation
and higher joint torques. These results demonstrate
the generalization capability of synthesized code policies
to unseen object geometries and initial grasp configurations
within the four object families.

\subsection{Humanoid Control}
We consider two humanoid control tasks: LAFAN1 motion tracking and box carrying with the Unitree G1 humanoid.
Each task instance is defined by a reference motion, with domain
randomization of foot friction, base center of mass, and joint
encoder biases. For box carrying, we additionally randomize
the box mass. We use SuperMimic~\cite{liao2026supermimicscalinghumanoidwholebody} as the
neural policy baseline for both tasks, with the same training and test instances.

For LAFAN1 motion tracking, we split LAFAN1~\citep{harvey2020robust} into
14 training and 4 test motions covering walking, running,
and sprinting. We extract motion windows of up to 10\,s
at 5\,s intervals, yielding 690 training and 200 held-out
test instances. The robot is initialized to the reference
state. Success requires completing the reference-motion window
without early termination, which occurs when the absolute
pelvis height error exceeds 0.25\,m or the absolute difference
in projected gravity $z$-components between the reference
and actual pelvis frames exceeds 0.8.
We also report mean per-keybody position error (MPKPE, cm),
which measures the world-frame position error across 14 bodies,
averaged over nonterminal steps and then across episodes.
See Table~\ref{tab:policy-interfaces} for code policy inputs and outputs.

For box carrying, we adopt 200 training and 50 test reference motions mainly from
OmniRetarget~\citep{yang2026omniretargetinteractionpreservingdatageneration}. Each motion
is evaluated with two randomization seeds, yielding 400
training and 100 held-out test instances. The robot and
box are initialized to their reference states. Box mass
varies from 1 to 3\,kg. The box geometry depends on the reference motion. Success requires
the robot to remain upright, lift the box to at least
half the reference height, maintain the box height no more
than 20\,cm below the reference during carrying, and achieve
final box position, orientation, and velocity errors within
10\,cm, $20^\circ$, and 0.1\,m/s, respectively.

As shown in Table~\ref{tab:humanoid}, our synthesized code
policy achieves a success rate of $100\%$ on both the training
and test sets for LAFAN1 motion tracking, with MPKPEs of 3.42\,cm
and 4.79\,cm, respectively. In comparison, SuperMimic achieves
success rates of $100.0\%$ and $96.0\%$, with substantially
higher MPKPEs of 11.78\,cm and 61.90\,cm, respectively.
For box carrying, our code policy achieves success rates
of $69.50\%$ and $71.00\%$ on the training and test sets,
respectively, below SuperMimic on the training set
(86.75\%) but slightly above it on the test set (69.00\%). These results demonstrate the generalization
capability of synthesized code policies to unseen reference
motions in both LAFAN1 motion tracking and box carrying.

Notably, because we imposed few constraints on the policy interface,
the agents synthesized an MPC-style code policy that reads the full
simulator state and uses MuJoCo for online dynamics prediction.
Full simulator state is unavailable on physical robots and violates the
matched-interface condition of H2, so the humanoid results do not serve
as evidence for H2. Even with this advantage, the success-rate gains over
SuperMimic are limited (100\% vs.\ 96\% for LAFAN1 motion tracking and 71\% vs.\
69\% for box carrying on the test sets). We still report these results,
as they suggest that whole-body humanoid control remains a weak point of
current code policies (Section~\ref{sec:limitations}).
We are currently developing real-time humanoid code policies under
deployable observation interfaces. Preliminary results are promising
but require further validation, and we acknowledge that matching the
performance of neural policies such as SuperMimic with code policies
under these constraints remains an open challenge.

\subsection{Real-World Experiments}
\label{sec:real-world}
\textbf{Dexterous grasping}. Our platform consists of an xArm7 manipulator equipped with an XHand.
Two Intel RealSense D435 depth cameras provide point clouds that are
fused into a scene point cloud; SAM~2~\citep{ravi2024sam2} segments
the target object to extract its point cloud. We train a code policy
in simulation for this robot system using 10,000 training instances
and evaluate it on 50 physical objects, allowing up to three attempts
per object. The target success criterion is to lift the object by at
least 5\,cm and hold it for 7\,s.

The code policy successfully grasps 48 of the 50 objects within three
attempts, yielding an object-level success rate of $96\%$. Figure~\ref{fig:real-world-grasping} shows three
successful examples and one failure. Failures primarily arise from point cloud perception errors
for relatively flat objects and slippage during the holding phase
for heavy objects.

\textbf{Bimanual lifting}. Our platform is a LinkHou dual-arm wheeled
robot equipped with two XHands. As in dexterous grasping, two Intel
RealSense D435 depth cameras provide a fused scene point cloud, from
which SAM~2 segments the object point cloud. We retrain a code policy in
simulation on the training instances of the bimanual lifting task.
Figure~\ref{fig:real-world-more} (top) shows the robot lifting a
cardboard box and holding it with both hands.

\textbf{In-hand manipulation}. We use a LEAP Hand to rotate objects about
the negative $z$-axis. Instead of object and contact-force information,
the agents are instructed to use a 30-frame history of joint positions
and joint targets as the policy input. We retrain a code policy in
simulation on the training instances of the in-hand manipulation task,
with initial grasps regenerated for the LEAP Hand.
Figure~\ref{fig:real-world-more} (middle, bottom) shows the policy
rotating a cylinder and a light bulb.

\section{Discussion and Limitations}
\label{sec:limitations}
Our results suggest that agent-synthesized code policies
can generalize well to unseen task instances across manipulation
and humanoid control tasks, and achieve competitive performance against
neural policies on manipulation tasks. These findings highlight code policy synthesis as a
promising complement to neural policy learning, particularly
in its ability to leverage prior knowledge, geometric
reasoning, and structured control algorithms for robot
policy acquisition.

Despite these promising results, synthesized code policies
still face challenges in highly dynamic, contact-rich tasks
that require rapid feedback and precise control, such as
in-hand manipulation and humanoid whole-body control. For the
humanoid tasks, the agents converged, without explicit interface
constraints, to an MPC-style policy that relies on the full
simulator state and on MuJoCo for online dynamics prediction.
Such a policy cannot be deployed on physical robots, and the
computational cost of online prediction further limits its
applicability to real-time control. Restricting the development
interface to deployable observations, as required by H2, is
therefore necessary both for a fair comparison with neural
policies and for real-world use. Future work includes
arbitrary-axis in-hand manipulation, real-time humanoid
policies under deployable observation interfaces, and broader
real-world evaluation.

\bibliographystyle{rssabbrvnat_short} %
\bibliography{references}

\begin{thebibliography}{31}
\providecommand{\natexlab}[1]{#1}
\providecommand{\url}[1]{\texttt{#1}}
\expandafter\ifx\csname urlstyle\endcsname\relax
  \providecommand{\doi}[1]{doi: #1}\else
  \providecommand{\doi}{doi: \begingroup \urlstyle{rm}\Url}\fi

\bibitem[{Anthropic}(2026)]{anthropic2026claudeopus55}
{Anthropic}.
\newblock Introducing {Claude Opus 5.5}.
\newblock \url{https://www.anthropic.com/claude-opus-5-5}, 2026.

\bibitem[Bagherieh et~al.(2026)Bagherieh, Balaji, Chen, Gonzalez, Heravi,
  Islam, Li, Regli, Ren, Švec, Yoon, Müller, and
  Koltun]{bagherieh2026agenticmanipulationpolicies}
O.~Bagherieh et~al.
\newblock On agentic manipulation policies, 2026.
\newblock \href{https://arxiv.org/abs/2611.09892}{arXiv:2611.09892}.

\bibitem[Chen et~al.(2026)Chen, Xie, Fu, Yu, Pacini, Bajamahal, Kim, Drake,
  Kim, Xue, Francis, Juette, Schaldenbrand, Seker, Wickramarachchi, Yoo, Wang,
  Murali, Sundaralingam, Sastry, Zhu, Fan, Huang, and
  Goldberg]{chen2026gapgraphaspolicymultiagentselflearning}
K.~Chen et~al.
\newblock {GaP}: A graph-as-policy multi-agent self-learning harness for
  variational automation tasks, 2026.
\newblock \href{https://arxiv.org/abs/2607.05369}{arXiv:2607.05369}.

\bibitem[Choi et~al.(2026)Choi, Ye, Bui, Shrivastava, Ryu, Tirumala, Wulfmeier,
  and Mehr]{choi2026hugollmswholebodypolicy}
S.~Choi et~al.
\newblock {HuGo}: {LLMs} as whole-body policy code designers for humanoid
  loco-manipulation, 2026.
\newblock \href{https://arxiv.org/abs/2609.30594}{arXiv:2609.30594}.

\bibitem[Elmaaroufi et~al.(2026)Elmaaroufi, Svegliato, Kalade, Schelle, Seshia,
  and Zaharia]{elmaaroufi2026rhocodingagentsecretly}
K.~Elmaaroufi et~al.
\newblock {RHO}: Your coding agent is secretly a roboticist, 2026.
\newblock \href{https://arxiv.org/abs/2606.16458}{arXiv:2606.16458}.

\bibitem[Fei et~al.(2026)Fei, Xu, Fang, Chen, Mu, Yang, Luo, and
  Shao]{fei2026trograspcrossembodimentdexterous}
X.~Fei et~al.
\newblock {T(R,O) Grasp++}: Cross-embodiment dexterous grasping in cluttered
  environments at scale, 2026.
\newblock \href{https://arxiv.org/abs/2610.25410}{arXiv:2610.25410}.

\bibitem[Fu et~al.(2026)Fu, Yu, El-Refai, Kou, Xue, Huang, Xiao, Wang, Niu, Li,
  Shi, Wu, Sastry, Zhu, Goldberg, and
  Fan]{fu2026capxframeworkbenchmarkingimproving}
L.~Fu et~al.
\newblock {CaP-X}: A framework for benchmarking and improving coding agents for
  robot manipulation, 2026.
\newblock \href{https://arxiv.org/abs/2603.22435}{arXiv:2603.22435}.

\bibitem[Harvey et~al.(2020)Harvey, Yurick, Nowrouzezahrai, and
  Pal]{harvey2020robust}
F.~G. Harvey et~al.
\newblock Robust motion in-betweening.
\newblock \emph{ACM Transactions on Graphics (Proceedings of ACM SIGGRAPH)},
  39\penalty0 (4), 2020.

\bibitem[Huang et~al.(2026)Huang, Zhang, Chen, Li, Wang, Lyu, Ye, Hong, Wang,
  Su, Xiong, Wu, Xie, Manderson, Ermon, Abbeel, Torralba, Song, Ye, and
  Du]{huang2026scalingonlineexplorationrobot}
R.~Huang et~al.
\newblock Scaling online exploration for robot agents, 2026.
\newblock \href{https://arxiv.org/abs/2610.22496}{arXiv:2610.22496}.

\bibitem[Liang et~al.(2023)Liang, Huang, Xia, Xu, Hausman, Ichter, Florence,
  and Zeng]{liang2023codepolicieslanguagemodel}
J.~Liang et~al.
\newblock Code as policies: Language model programs for embodied control, 2023.
\newblock \href{https://arxiv.org/abs/2209.07753}{arXiv:2209.07753}.

\bibitem[Liao et~al.(2026)Liao, Shao, Long, Zakka, Horowitz, Abbeel, and
  Sreenath]{liao2026supermimicscalinghumanoidwholebody}
Q.~Liao et~al.
\newblock {SuperMimic}: Scaling humanoid whole-body control with one
  differentiable world model, 2026.
\newblock \href{https://arxiv.org/abs/2610.28480}{arXiv:2610.28480}.

\bibitem[Liu et~al.(2026{\natexlab{a}})Liu, Mao, Hsu, Kaelbling, and
  Lozano-Pérez]{liu2026rapidrobotagenticprogramming}
Y.~Liu et~al.
\newblock {RAPID}: Robot agentic programming from demonstrations,
  2026{\natexlab{a}}.
\newblock \href{https://arxiv.org/abs/2609.30249}{arXiv:2609.30249}.

\bibitem[Liu et~al.(2026{\natexlab{b}})Liu, Qiao, Tie, Liu, Lou, Gao, Xu, and
  Shao]{liu2026contactexplorercontactcoverageguidedexploration}
Z.~Liu et~al.
\newblock {ContactExplorer}: Contact coverage-guided exploration for
  general-purpose dexterous manipulation, 2026{\natexlab{b}}.
\newblock \href{https://arxiv.org/abs/2603.10971}{arXiv:2603.10971}.

\bibitem[Lu et~al.(2026)Lu, Wu, Kou, Lin, Fu, Xiao, Mandlekar, Xu, Shi,
  Goldberg, Chen, Chowdhury, Kautz, Zhu, Fan, and
  Wang]{lu2026aspireagenticskillsdiscovery}
R.~Lu et~al.
\newblock {ASPIRE}: Agentic /skills discovery for robotics, 2026.
\newblock \href{https://arxiv.org/abs/2607.00272}{arXiv:2607.00272}.

\bibitem[Ma et~al.(2024{\natexlab{a}})Ma, Liang, Wang, Huang, Bastani,
  Jayaraman, Zhu, Fan, and Anandkumar]{ma2024eurekahumanlevelrewarddesign}
Y.~J. Ma et~al.
\newblock Eureka: Human-level reward design via coding large language models,
  2024{\natexlab{a}}.
\newblock \href{https://arxiv.org/abs/2310.12931}{arXiv:2310.12931}.

\bibitem[Ma et~al.(2024{\natexlab{b}})Ma, Liang, Wang, Zhu, Fan, Bastani, and
  Jayaraman]{Ma-RSS-24}
Y.~J. Ma et~al.
\newblock {DrEureka}: Language model guided sim-to-real transfer.
\newblock In \emph{Proceedings of Robotics: Science and Systems},
  2024{\natexlab{b}}.

\bibitem[Mu et~al.(2024)Mu, Chen, Zhang, Chen, Yu, Ge, Chen, Liang, Hu, Tao,
  Sun, Yu, Yang, Shao, Wang, Dai, Qiao, Ding, and Luo]{pmlr-v235-mu24a}
Y.~Mu et~al.
\newblock {R}obo{C}ode{X}: Multimodal code generation for robotic behavior
  synthesis.
\newblock In \emph{Proceedings of the 41st International Conference on Machine
  Learning}, pages 36434--36454, 2024.

\bibitem[Peng et~al.(2018)Peng, Abbeel, Levine, and van~de
  Panne]{peng2018deepmimicexampleguideddeepreinforcement}
X.~B. Peng et~al.
\newblock {DeepMimic}: Example-guided deep reinforcement learning of
  physics-based character skills, 2018.
\newblock \href{https://arxiv.org/abs/1804.02717}{arXiv:1804.02717}.

\bibitem[Qi et~al.(2023)Qi, Kumar, Calandra, Ma, and Malik]{pmlr-v205-qi23a}
H.~Qi et~al.
\newblock In-hand object rotation via rapid motor adaptation.
\newblock In \emph{Proceedings of The 6th Conference on Robot Learning}, pages
  1722--1732, 2023.

\bibitem[Ravi et~al.(2024)Ravi, Gabeur, Hu, Hu, Ryali, Ma, Khedr, R{\"a}dle,
  Rolland, Gustafson, Mintun, Pan, Alwala, Carion, Wu, Girshick, Doll{\'a}r,
  and Feichtenhofer]{ravi2024sam2}
N.~Ravi et~al.
\newblock {SAM} 2: Segment anything in images and videos, 2024.
\newblock \href{https://arxiv.org/abs/2408.00714}{arXiv:2408.00714}.

\bibitem[Ruan et~al.(2026)Ruan, Lv, Zhang, Huang, Zhang, Wang, Si, Yang, Jiang,
  Duan, Ni, Bi, Wang, Fan, Li, Fu, Zhang, Wang, Xie, and
  Zhou]{ruan2026pyruadexlearningprogrammaticpolicies}
F.~Ruan et~al.
\newblock {PyRUA-Dex}: Learning programmatic policies for dexterous bimanual
  manipulation with coding agents, 2026.
\newblock \href{https://arxiv.org/abs/2611.33144}{arXiv:2611.33144}.

\bibitem[Schulman et~al.(2017)Schulman, Wolski, Dhariwal, Radford, and
  Klimov]{schulman2017proximalpolicyoptimizationalgorithms}
J.~Schulman et~al.
\newblock Proximal policy optimization algorithms, 2017.
\newblock \href{https://arxiv.org/abs/1707.06347}{arXiv:1707.06347}.

\bibitem[Shi et~al.(2026)Shi, Yang, Chao, Wan, Shao, Lei, Qian, Le, Chaudhari,
  Daniilidis, Wen, and Jayaraman]{shi2026maestroorchestratingroboticsmodules}
J.~Shi et~al.
\newblock {MAESTRO}: Orchestrating robotics modules with coding agents for
  zero-shot generalist robots, 2026.
\newblock \href{https://arxiv.org/abs/2511.00917}{arXiv:2511.00917}.

\bibitem[Wan et~al.(2023)Wan, Geng, Liu, Shan, Yang, Yi, and
  Wang]{Wan_2023_ICCV}
W.~Wan et~al.
\newblock {UniDexGrasp++}: Improving dexterous grasping policy learning via
  geometry-aware curriculum and iterative generalist-specialist learning.
\newblock In \emph{Proceedings of the IEEE/CVF International Conference on
  Computer Vision (ICCV)}, pages 3891--3902, 2023.

\bibitem[Wang et~al.(2026{\natexlab{a}})Wang, Bi, Jiang, Si, Huang, Chen, Li,
  Li, Li, and Zhou]{wang2026pyruarealrobotexplorationadaptive}
Q.~Wang et~al.
\newblock {PyRUA-REAL}: Robot exploration and adaptive learning through {RSI}
  in the real world, 2026{\natexlab{a}}.
\newblock \href{https://arxiv.org/abs/2611.06768}{arXiv:2611.06768}.

\bibitem[Wang et~al.(2026{\natexlab{b}})Wang, Jiang, Deng, Xue, Ye, Duan,
  Haghtalab, Sastry, Abbeel, and Qi]{wang2026reconstructpracticerealguided}
Y.-J. Wang et~al.
\newblock Reconstruct, practice, go real: Guided self-improvement for embodied
  agents, 2026{\natexlab{b}}.
\newblock \href{https://arxiv.org/abs/2610.02204}{arXiv:2610.02204}.

\bibitem[Xiao et~al.(2026)Xiao, Xie, Zhang, Lin, Fu, Xue, Lu, Yang, Dai, Wang,
  Wu, Wang, Sastry, Goldberg, Fan, Zhu, and
  Shi]{xiao2026enpireagenticrobotpolicy}
W.~Xiao et~al.
\newblock {ENPIRE}: Agentic robot policy self-improvement in the real world,
  2026.
\newblock \href{https://arxiv.org/abs/2606.19980}{arXiv:2606.19980}.

\bibitem[Xu et~al.(2026)Xu, Liu, Gui, Guo, Jiang, Zhang, Xu, Gao, and
  Shao]{11282959}
L.~Xu et~al.
\newblock {DexSinGrasp}: Learning a unified policy for dexterous object
  singulation and grasping in densely cluttered environments.
\newblock \emph{IEEE Robotics and Automation Letters}, 11\penalty0
  (2):\penalty0 1346--1353, 2026.

\bibitem[Yang et~al.(2026)Yang, Huang, Wu, Kanazawa, Abbeel, Sferrazza, Liu,
  Duan, and Shi]{yang2026omniretargetinteractionpreservingdatageneration}
L.~Yang et~al.
\newblock {OmniRetarget}: Interaction-preserving data generation for humanoid
  whole-body loco-manipulation and scene interaction, 2026.
\newblock \href{https://arxiv.org/abs/2509.26633}{arXiv:2509.26633}.

\bibitem[Zhang et~al.(2025)Zhang, Liu, Li, Yu, Geng, Ding, Chen, and
  Wang]{pmlr-v270-zhang25j}
J.~Zhang et~al.
\newblock {DexGraspNet} 2.0: Learning generative dexterous grasping in
  large-scale synthetic cluttered scenes.
\newblock In \emph{Proceedings of The 8th Conference on Robot Learning}, pages
  5106--5133, 2025.

\bibitem[Zhang et~al.(2026)Zhang, Zhang, Gao, Li, Liu, Nie, Zhu, Qiu, Yan, Liu,
  Tang, Rao, Fang, Wei, Wang, Ding, and Yu]{zhang2026harnessvlasteeringfrozen}
Y.~Zhang et~al.
\newblock Harness {VLA}: Steering frozen {VLAs} into reliable manipulation
  primitives via memory-guided agents, 2026.
\newblock \href{https://arxiv.org/abs/2607.08448}{arXiv:2607.08448}.

\end{thebibliography}
\end{document}